\pdfoutput=1
\documentclass[11pt]{article}
\usepackage[letterpaper,left=1in,bottom=1in,top=1in,right=1in]{geometry}

\usepackage[utf8]{inputenc}
\usepackage[T1]{fontenc}
\usepackage[english]{babel}

\usepackage{microtype}

\usepackage{setspace}
\usepackage[en-GB]{datetime2}
\DTMlangsetup[en-GB]{showdayofmonth=false}

\usepackage{titlesec}
\usepackage{titletoc}
\usepackage{enumitem}

\usepackage{tikz}
\usepackage{caption}

\usepackage{xcolor}
\definecolor{linkblue}{RGB}{0,0,139}

\usepackage{amsmath}
\allowdisplaybreaks[4]
\usepackage{amssymb}
\usepackage{mathtools}
\usepackage{amsthm}

\newcommand{\newsiblingtheorem}[2]{%
  \newtheorem{#1}[theorem]{#2}%
  \AddToHook{env/#1/begin}{\crefalias{theorem}{#1}}}

\theoremstyle{plain}
\newtheorem{theorem}{Theorem}
\newsiblingtheorem{lemma}{Lemma}
\newsiblingtheorem{corollary}{Corollary}
\newsiblingtheorem{claim}{Claim}

\newcommand{\cH}{\mathcal{H}}
\newcommand{\cX}{\mathcal{X}}
\newcommand{\cS}{\mathcal{S}}
\newcommand{\VC}{\operatorname{VC}}

\usepackage[numbers]{natbib}
\usepackage{hyperref}
\hypersetup{
    colorlinks=true,
    linkcolor=linkblue,
    citecolor=linkblue,
    urlcolor=linkblue,
    linktocpage=true,
    breaklinks=true,
    pdftitle={Proper Sample Compression Requires Exponential Size}
}
\usepackage[capitalize,noabbrev]{cleveref}
\crefname{claim}{Claim}{Claims}

\newenvironment{keywords}{\vspace{-\baselineskip} \leftskip 30pt \rightskip 30pt \noindent \ignorespaces \small {\bfseries Keywords:}}{\par}

\title{Proper Sample Compression Requires Exponential Size}
\author{
    Steve Hanneke\thanks{Department of Computer Science, Purdue University, USA. Email: \texttt{steve.hanneke@gmail.com}} \and
    Amirreza Shaeiri\thanks{Department of Computer Science, Purdue University, USA. Email: \texttt{amirreza.shaeiri@gmail.com}}
}

\date{\today}

\begin{document}

\pagenumbering{roman}
\maketitle

\thispagestyle{empty}

\begin{abstract}
A sample compression scheme is \emph{proper} if the reconstructed hypothesis always belongs to the concept class. We prove that for every sufficiently large $d$, there is a countable binary concept class of VC dimension $d$ on a countable domain for which every proper scheme must retain $2^{\Omega(d)}$ examples, even with an arbitrarily large but fixed amount of side information. The lower bound already holds for samples on which exactly one concept in the class agrees with the all-zero labeling. Together with the recent upper bound of Chernikov (2026), this gives the proper sample compression theorem: as a function of $d$, the smallest total size that suffices for proper compression of every class of VC dimension $d$ is $2^{\Theta(d)}$. In particular, our result refutes the proper variant of the linear sample compression conjecture and, in answer to a question of Chernikov, rules out any polynomial bound.\\
\end{abstract}


\clearpage

\pagenumbering{arabic}

\section{Introduction}\label{sec:intro}

Suppose that finitely many points on the real line are labeled by an unknown interval, where a point is positive if it lies in the interval and negative otherwise. To remember all the labels, it suffices to keep the leftmost and rightmost positive examples, which may coincide, and return the interval they span. If there are no positive examples, we return the empty interval. Similarly, for linearly separable data with both labels present, a complete set of support vectors determines the output of a hard-margin support vector machine \cite{HK21}, and the rest of the sample can be forgotten.

\emph{Sample compression schemes}, introduced by Littlestone and Warmuth \cite{LW86}, capture this phenomenon in general. Given a finite sample labeled by an unknown concept from a known class, a scheme retains a few examples and possibly some side information. From these alone, its reconstruction map must produce a hypothesis that is consistent with the whole sample. We seek a bound on the total size of this description that is independent of the sample size.

Littlestone and Warmuth showed that compression implies learnability in the probably approximately correct (PAC) model, under the usual measurability assumptions, which we do not repeat below. Indeed, a hypothesis that is described by a few examples and agrees with a much larger random sample is likely to be accurate on new examples. They asked whether the converse holds, that is, whether every learnable class (equivalently, every class of finite VC dimension \cite{BEHW89}) has a scheme of bounded size. The answer came almost thirty years later, when Moran and Yehudayoff \cite{MY16} proved that every class of VC dimension $d$ has a scheme of size $2^{O(d)}$. Is the exponential dependence on $d$ necessary? It took another ten years to find out that it is not. Cai et al.\ \cite{CGJ+26} obtained schemes of size $O(d^2\log^2d)$. Y.~Huang \cite{Hua26} soon reduced the bound to $O(d^2)$, even for \emph{unlabeled} compression, in which the retained examples are sent without their labels. The same bound for labeled compression was also obtained by W.~Huang and Lu \cite{HL26} and by Li \cite{Li26}. The \emph{sample compression conjecture} \cite{FW95,War03}, which asserts that even size $O(d)$ suffices, is still open.\looseness=-1

So far, we have only asked how much must be retained. It is equally natural to ask what the reconstruction map returns. In the example of intervals, it returns an interval. The schemes of Moran and Yehudayoff and of Cai et al., however, return a (weighted) majority vote of concepts in the class. Such a vote agrees with the whole sample, but it need not belong to the class. For instance, the majority vote of three intervals can be the union of two disjoint intervals. Thus, we recover all the labels, but not always a concept that explains them.

To recover such a concept, we need a \emph{proper} scheme, one whose reconstruction always belongs to the class. Proper schemes are known for many natural classes, and Ben-David et al.\ \cite{BDHMSY17} asked whether every class of finite VC dimension has a proper scheme of bounded size. Recently, Chernikov \cite{Che26} gave a positive answer, with proper schemes of size $2^{O(d)}$.

Proper compression is therefore in the same position as general compression was ten years ago: there is a bound that depends only on the VC dimension, but it is exponential. A standard counting argument gives only a linear lower bound in the worst case (see \cite[Section~6.4]{FW95} for the classical subset formulation). It is tempting to expect that history will repeat itself, and that the exponential dependence can be avoided once more. Realizable PAC learning suggests as much, since properness costs little there. Indeed, any consistent proper learner needs at most $O(\log(1/\varepsilon))$ times as many examples as an optimal learner, proper or not, for small error $\varepsilon$ and fixed high confidence \cite{BEHW89,Han16}. This leads to a question of Chernikov \cite[Problem~3.16]{Che26}, which we paraphrase as follows.\looseness=-1
\begin{center}
\emph{Does every concept class of VC dimension $d$ admit a proper labeled compression scheme\\* of total size polynomial in $d$, or even $O(d)$?}
\end{center}

The answer is negative, and this time, history does not repeat itself. For every sufficiently large $d$, there is a class of VC dimension $d$ for which every proper scheme must retain $2^{\Omega(d)}$ examples, even with an arbitrarily large but fixed amount of side information. Together with the upper bound of Chernikov, this gives the proper sample compression theorem: as a function of $d$, the smallest total size that suffices for proper compression of every class of VC dimension $d$ is $2^{\Theta(d)}$. In particular, the proper variant of the sample compression conjecture is false. The analogy with PAC learning fails as well: the price of properness, which is at most a logarithmic factor there, is exponential in $d$ for sample compression. Indeed, without properness, size $O(d^2)$ always suffices.

Perhaps surprisingly, this price must be paid even if all labels in the sample are zero. If we did not insist on properness, we could forget such a sample altogether and return the zero function. However, this function does not belong to the class that we construct. On each of the samples that we use for our lower bound, exactly one concept agrees with the all-zero labeling, so a proper scheme must recover that concept. This alone does not force the scheme to retain many examples, as the following simple example shows.

\begin{figure}[t]
\centering
\begin{tikzpicture}[font=\small,
  given/.style={circle,draw=linkblue!70,fill=linkblue!7,minimum size=0.58cm,inner sep=0pt}]
  \foreach \i in {1,...,7}
    \node[given] at (90-40*\i:1.35) {$0$};
  \node[circle,draw=black!45,dashed,minimum size=0.58cm,inner sep=0pt] at (90:1.35) {};
  \node[circle,draw=linkblue,fill=linkblue,text=white,minimum size=0.58cm,inner sep=0pt] at (130:1.35) {$0$};
  \draw[->,linkblue,semithick] (124:1.82) arc[start angle=124,end angle=96,radius=1.82];
\end{tikzpicture}
\caption{A sample that contains every point of a cycle except one, with all labels zero. To recover the indicator function of the missing point, it suffices to retain the point just before it.}
\label{fig:cycle}
\end{figure}
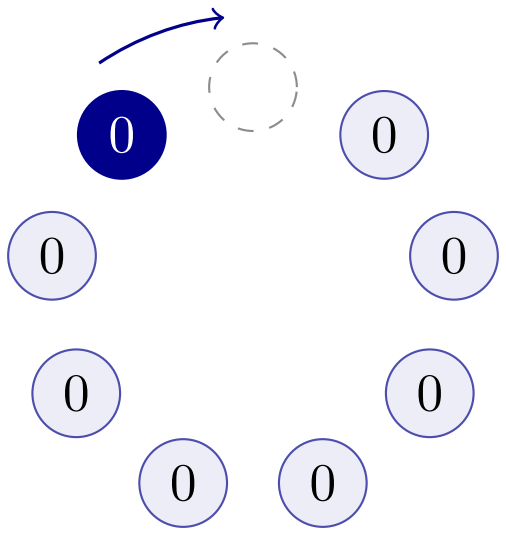

Consider the class of indicator functions of single points on a cycle, and a sample that contains every point except one, with all labels zero (\cref{fig:cycle}). The only consistent concept is the indicator function of the missing point, and if we remove even one example from the sample, then a second concept becomes consistent. Nevertheless, it suffices to retain one example. We fix an orientation of the cycle, keep the point just before the missing one, and let the reconstruction map return the indicator function of the next point (see also \cite[Section~2]{CCMRV23}). The retained label is always zero, so the concept is encoded in our choice of the example.

A lower bound must rule out every such encoding. To force a scheme to retain $k$ examples, we construct random samples whose number of points depends only on $k$, although the class can contain arbitrarily many concepts. Then the number of ways to choose fewer than $k$ examples from a sample is also bounded in terms of $k$, and we show that each fixed choice reveals the consistent concept only with a very small probability, which tends to zero as the class grows. Hence, for some sample, no such choice suffices. The main difficulty is to achieve this with a class whose VC dimension is only $O(\log k)$. We construct finite classes recursively and then combine them. In each of these finite classes, as on the cycle, every concept except the consistent one disagrees with the sample on exactly one point, and this helps us keep the VC dimension small. The proof is elementary and self-contained, and it is given in \cref{sec:proof}.

\subsection{Results}\label{sec:results}

We begin with the definitions. Let $\cX$ be a set, which we call the \emph{domain}, and let $\cH\subseteq\{0,1\}^{\cX}$ be a nonempty \emph{concept class}, whose members are called \emph{concepts}. A \emph{sample} is a pair $(B,\ell)$, where $B\subseteq\cX$ is finite and $\ell\colon B\to\{0,1\}$. A function $h\colon\cX\to\{0,1\}$ is \emph{consistent} with $(B,\ell)$ if $h(x)=\ell(x)$ for all $x\in B$, and the sample is \emph{realizable} if some concept in $\cH$ is consistent with it. A finite set $B\subseteq\cX$ is \emph{shattered} by $\cH$ if every sample $(B,\ell)$ is realizable, and the \emph{VC dimension} $\VC(\cH)$ is the largest size of a shattered set, or $\infty$ if there is no largest one \cite{VC71}.

We use the following variant of labeled sample compression \cite{LW86,MY16}. A \emph{labeled sample compression scheme} for $\cH$ with \emph{kernel size} $\kappa$ and \emph{side information} $I$, where $\kappa$ is a nonnegative integer and $I$ is a fixed finite nonempty set, consists of two maps. Given a realizable sample $(B,\ell)$, the \emph{compression map} selects a sequence of at most $\kappa$ examples $(x,\ell(x))$ with $x\in B$, and a \emph{tag} from $I$. The sample itself has no order, but the sequence does, and it may repeat examples, with each occurrence counting toward $\kappa$. To every sequence of at most $\kappa$ labeled examples and every tag in $I$, the \emph{reconstruction map} assigns a function from $\cX$ to $\{0,1\}$. For the sequence and tag selected by the compression map, this function must be consistent with $(B,\ell)$. The scheme is \emph{proper} if the reconstruction map always returns a concept in $\cH$. Its \emph{total size} is $\kappa+\log_2|I|$.

In the formulation of Moran and Yehudayoff \cite{MY16} and Chernikov \cite{Che26}, the retained examples form a subset of the sample. To turn such a scheme into one of ours, we list these examples in any order and ignore order and repetitions when reconstructing. If the original reconstruction map is undefined on the resulting input, we return a fixed concept in $\cH$. This preserves both size and properness, so our lower bounds also hold for their schemes.

Our main result is the following lower bound.

\begin{theorem}\label{thm:main}
There is a universal constant $c>0$ such that the following hold for every sufficiently large integer $d$.
\begin{enumerate}[label=(\roman*)]
\item There is a countable concept class of VC dimension $d$ on a countable domain for which every proper labeled sample compression scheme has kernel size at least $2^{cd}$.
\item For every integer $M\ge1$, there is a concept class of VC dimension $d$ on a finite domain for which every proper labeled sample compression scheme with at most $M$ tags has kernel size at least $2^{cd}$.
\end{enumerate}
In both cases, the lower bound holds even if we require consistency only on samples with all labels zero and a unique consistent concept.
\end{theorem}

The class in part~(i) does not depend on the number of tags. For classes on finite domains, this is not possible, since there are only finitely many concepts, and with enough tags, a tag alone can name any of them. Therefore, the class in part~(ii) depends on $M$. Nevertheless, part~(ii) also implies a lower bound on the total size. Indeed, take $M=2^{\lceil2^{cd}\rceil}$. Then every proper scheme for the class in part~(ii) either retains at least $2^{cd}$ examples or uses more than $2^{cd}$ bits of side information. Hence, the theorem of Chernikov \cite{Che26} is optimal up to the constant in the exponent.

\begin{corollary}[Proper sample compression theorem]\label{cor:size}
As a function of $d$, the smallest total size that suffices for proper labeled sample compression of every concept class of VC dimension $d$ is $2^{\Theta(d)}$. The upper bound is due to Chernikov \cite{Che26}, and the lower bound already holds for finite domains.
\end{corollary}

Our lower bound also applies to a closely related notion, \emph{monotone} compression. Here, the input is a finite set $B$ that is contained in some member of a given set family, and we must specify such a member by a short sequence of points of $B$, possibly with repetitions. Ben-David et al.\ \cite[Definition~3]{BDHMSY17} introduced this notion, allowing the reconstruction map to depend on an upper bound on $|B|$. With this convention in both models, they showed that proper compression admits a size bound depending only on the VC dimension if and only if monotone compression does \cite[Corollary~1]{BDHMSY17}.

To apply our lower bound, we identify every concept with the set of points that it labels zero. Then the VC dimension does not change, and the samples that we use to prove \cref{thm:main} become inputs for monotone compression. For fixed $d$, these samples all have the same size, so the lower bound holds even if the reconstruction map is given $|B|$ itself. As the theorem of Chernikov also gives monotone schemes of size $2^{O(d)}$ \cite{Che26}, the smallest size that suffices for monotone compression of every set family of VC dimension $d$ is $2^{\Theta(d)}$ as well.

\subsection{Related Work}\label{sec:related}

Proper schemes have a long history for classes with additional structure. On finite domains, schemes of size at most the VC dimension were given for intersection-closed classes \cite{HSW90,FW95} and for maximum classes \cite{Flo89,FW95}. Later, such schemes were found for extremal classes \cite{MW16} and for the topes of complexes of oriented matroids \cite{CKP24}. For maximum classes, it turned out that the retained examples do not even need labels \cite{CCMW22}. Balls of arbitrary radius admit proper schemes of constant size in several families of graphs, including finite trees and cycles \cite{CCMRV23}. \Cref{thm:main} shows that such bounds do not extend to general classes.

Another natural requirement on a compression scheme is stability. A scheme is \emph{stable} if the reconstructed hypothesis does not change when we remove any of the discarded examples from the sample. A stronger definition requires the compressed message itself to remain unchanged. Stability improves generalization guarantees \cite{BHMZ20,HK21}. Benevides et al.\ \cite{BCIM26} and Hanneke and Shaeiri \cite[Theorem~2]{HS26} proved quadratic lower bounds on the number of examples retained by stable schemes, and Wu \cite[Theorem~1]{Wu26} proved an exponential one. These bounds hold even for improper schemes. Without stability, however, the classes constructed by Hanneke and Shaeiri and by Wu admit proper schemes of total size $O(d)$, so their bounds do not imply ours.

If we require both properness and stability, then arbitrarily many examples can be necessary even at VC dimension one. Bousquet et al.\ \cite[Remark~18]{BHMZ20} proved this for the stronger definition using \emph{hollow stars}, that is, unrealizable labelings that become realizable when any one label is changed. For the weaker definition, consider the class of singletons on an $n$-point cycle (\cref{fig:cycle}). Let $S_x$ be the all-zero sample omitting $x$. For distinct $x,y$, a proper stable scheme must retain $y$ on $S_x$ or $x$ on $S_y$. Otherwise, stability would force the reconstruction on $S_x\cap S_y$ to be both the indicator of $x$ and that of $y$. There are $n(n-1)/2$ pairs and $n$ samples, so at least $(n-1)/2$ examples are retained on some $S_x$. Without stability, one example suffices, so our lower bound needs a different construction.

Finally, properness has also been studied for learning itself. In PAC learning, some classes have no proper learner that avoids the logarithmic factor mentioned above \cite{BHMZ20}. In multiclass learning with infinitely many labels, there are even learnable classes that cannot be learned properly \cite{DS14,AHV25}. The same separation occurs in adversarially robust learning \cite{MHS19}. Proper compression lies between these two extremes: it is possible for every class of finite VC dimension \cite{Che26}, but it can require schemes of exponential size.

\section{Proof of the Main Theorem}\label{sec:proof}

Throughout this section, we call the points of the domain \emph{tests}. We say that a test $x$ \emph{rejects} a concept $h$ if $h(x)=1$, and that $h$ \emph{passes} $x$ otherwise. Thus, a concept is consistent with a sample in which all labels are zero if and only if it passes every test in the sample.

For a positive integer $t$, write $[t]=\{1,\ldots,t\}$. Fix integers $k\ge1$ and $q\ge2$. We construct a finite concept class in $k$ rounds, together with a random list of tests and a random concept, called the \emph{target}. After every round, the following property will hold for every outcome of the random choices:
\begin{equation}\label{eq:once}
\parbox{0.8\linewidth}{\centering\emph{the target passes all the tests in the list, and every other concept is rejected by exactly one of them.}}
\end{equation}
Consider the sample consisting of the tests in the final list, all labeled zero. By \eqref{eq:once}, the target is the unique consistent concept, so every proper scheme must recover it from the retained examples and the tag. We will show that this requires at least $k$ examples in the worst case when $q$ is large enough compared to $k$ and the number of tags. For uniqueness alone, it would suffice to reject every other concept at least once. Ruling out a second rejection will help us keep the VC dimension logarithmic in $k$, no matter how large $q$ is. \Cref{thm:main} then follows by taking $k$ exponential in $d$.

\subsection{Construction}\label{sec:construction}

We start with a single concept, the target, and an empty list, so \eqref{eq:once} holds. Each round has a prescribed word length. We extend each concept in all possible ways by appending a word of that length over $[q]$. Thus, after $j$ rounds, a concept is a sequence of $j$ words. We append an independent uniform word to the target and modify the list accordingly. We refer to the concepts, tests, list, and target before the round as \emph{old}, and to those after the round as \emph{new}.

Let $a$ be the word that we append to the target. The simplest way to modify the list is to keep the old tests and add one test that rejects a concept if its last word differs from $a$. After $k$ rounds, the list consists of $k$ tests, one for each word of the target. If we choose in advance which $k-1$ tests to see, we learn nothing about the remaining word. However, these $k$ tests are shattered. Indeed, a concept can agree with the target in any prescribed set of rounds and differ from it in every other round. For $k\ge2$, a concept can even be rejected by all $k$ tests, so \eqref{eq:once} fails.

To restore \eqref{eq:once}, we record some of the letters of $a$ in each old test. We say that the test \emph{shows} these letters and allow it to reject a concept only if its last word agrees with $a$ at every position shown. If every old test showed all of $a$, the old tests could reject only concepts with last word $a$, leaving all others to the added test. This would ensure \eqref{eq:once}. From the second round onward, however, any tests that identified the old target would then identify the new one as well. Therefore, the word $a$ has a separate letter for each set $S$ of at most $k$ tests that can occur together in the old list. All old tests except those in $S$ show this letter. Thus no set of at most $k$ old tests reveals the whole word $a$.

Now suppose we append to an old concept $h$ a word that differs from $a$. An old test rejects the new concept precisely when it rejects $h$ and shows none of the letters on which the two words differ. Such a test must lie in the intersection of the corresponding sets $S$. The tests in this intersection can occur together in some old list, so by \eqref{eq:once} at most one of them rejects $h$. We call this test, if it exists, the candidate. If the candidate occurs in the actual old list, it rejects the new concept. Otherwise, one of the added tests must do so.

Each added test shows the whole word $a$, so it can determine the candidate, if any, from the concept. A single default test handles the case in which there is no candidate. But how can we tell whether a given candidate occurs in the old list? If an added test also showed an old test, whoever saw it would get two tests for the price of one. We therefore give each old test a random name. The letters of $a$ are now indexed by sets of names, and the candidate is itself a name. Each name specifies a position in the old list. For each position, we add three tests to compare the assigned name with any candidate for that position. If the names differ, exactly one of the three detects the difference, yet each comparison on its own reveals little about the old test.

\paragraph{Names.}
We call the positions in the list \emph{slots}. Fix a round $j$ and an old slot $t$. We identify the finitely many tests that can occur in $t$ before this round with distinct elements of $\mathbb Z/n\mathbb Z$. Both the positive integer $n=n_{j,t}$ and the identification are fixed in advance. For $u,v\in(\mathbb Z/n\mathbb Z)^n$ and $i\in[n]$, let
\[
e_i=e_i(u,v)=(t,i,v_1,\ldots,v_i,u_i,\ldots,u_n).
\]
As $i$ increases, the letters of $u$ give way to those of $v$, one at a time. We call $e_i$ a \emph{name} and $u_i+v_i$ its \emph{color}. If this color represents a test in slot $t$, then $e_i$ is a name of that test and rejects a concept precisely when the test does. Otherwise, $e_i$ names no test.

Let $P_{\mathrm{ref}}$ be the law under which $u,v\in(\mathbb Z/n\mathbb Z)^n$ and $r\in[n]$ are uniform and independent. For $\beta\in\mathbb Z/n\mathbb Z$, let $P_\beta=P_{\mathrm{ref}}(\,\cdot\mid E_\beta)$, where
\[
E_\beta=\bigl\{r\text{ is the first index }i\in[n]\text{ for which }e_i\text{ has color }\beta\bigr\}.
\]

To name a test $\beta$, we draw $(u,v,r)$ from $P_\beta$ and assign it the name $e_r$. Given a name $f$ in the same slot, how can we verify that $f\ne e_r$? If $f\ne e_r$, then either $f$ occurs in $(e_1,\ldots,e_{r-1})$, or it occurs in $(e_{r+1},\ldots,e_n)$, or it is absent from $(e_1,\ldots,e_n)$. Since the names $e_1,\ldots,e_n$ are distinct, these cases are mutually exclusive, and each can be verified from the corresponding sequence alone. We call these sequences the three \emph{displays} of $\beta$. All three come from the same draw as $e_r$ and may contain names of unused colors. The first display is empty if $r=1$, and the second is empty if $r=n$.

The assigned name $e_r$ reveals the test $\beta$ through its color $u_r+v_r$. The first display omits $v_r$, the second omits $u_r$, and the third shows the whole sequence without marking $e_r$. Under $P_{\mathrm{ref}}$, each of $v_r$, $u_r$, and $r$ is independent of the corresponding display. The following lemma shows that conditioning on $E_\beta$ can increase the probability of any given value of a single display by at most a factor of two.

\begin{lemma}\label{lem:display}
For any one display $D$, any possible value $D_0$, and any $\beta\in\mathbb Z/n\mathbb Z$,
\[
P_\beta[D=D_0]\le2P_{\mathrm{ref}}[D=D_0].
\]
\end{lemma}

\begin{proof}
We write $\Pr$ for probability under $P_{\mathrm{ref}}$. The colors of $e_1,\ldots,e_n$ are independent and uniform, so $\beta$ is among them with probability $1-(1-1/n)^n\ge1/2$. If this happens, then $r$ is the first index of color $\beta$ with probability $1/n$. Hence, $\Pr[E_\beta]\ge1/(2n)$.

We claim that $\Pr[E_\beta\mid D=D_0]\le1/n$. For the first display, condition on $r$, $u$, and $v_1,\ldots,v_{r-1}$, and for the second, on $r$, $v$, and $u_{r+1},\ldots,u_n$. In either case, the display is fixed, while the color $u_r+v_r$ remains uniform. For the third display, condition on $u$ and $v$. This fixes the display and leaves $r$ uniform. Even if the color $\beta$ occurs several times, at most one value of $r$ satisfies $E_\beta$. In each case, the conditional probability of $E_\beta$ is at most $1/n$. Averaging over the choices that give $D=D_0$ proves the claim.

By Bayes' rule, we conclude that
\[
P_\beta[D=D_0]=\frac{\Pr[E_\beta\mid D=D_0]}{\Pr[E_\beta]}\cdot\Pr[D=D_0]\le2\Pr[D=D_0].\qedhere
\]
\end{proof}

It is important here that we see only one display. The length of the first display gives $r$, and the third display then reveals $e_r$.

\paragraph{One round.}
Let $\cS=\cS_j$ consist of all sets of at most $k$ names that can be assigned simultaneously to tests in some possible old list. Since we consider all outcomes of the preceding rounds, $\cS$ is fixed in advance. It is finite and contains $\varnothing$. Assume inductively that \eqref{eq:once} holds for every possible old list. Then no two names in any $S\in\cS$ reject the same old concept. Given the actual old list, we name its tests as above, drawing the triples $(u,v,r)$ independently for the different slots.

The new concepts are the pairs $(h,z)$, where $h$ is an old concept and $z\in[q]^{\cS}$ is a word whose letters $z_S$ are indexed by the sets $S\in\cS$. We choose a word $a$ uniformly from $[q]^{\cS}$, independently of all random choices made so far, including the triples just drawn. If $h^\star$ is the old target, then the new target is $(h^\star,a)$.

It remains to define the new tests. A test consists of its slot and of the data that it \emph{shows}, and this is all that a reconstruction map learns from it. Each old slot keeps its index. If we assign the name $e$ to the old test in a slot, then the new test in this slot shows $e$ and all letters $a_S$ with $e\notin S$. It rejects $(h,z)$ if $e$ rejects $h$ and $z_S=a_S$ for all $S\in\cS$ with $e\notin S$.

Consider now a concept $(h,z)$ with $z\ne a$. In an old slot, the new test rejects $(h,z)$ if and only if the assigned name $e$ rejects $h$ and belongs to every $S\in\cS$ with $z_S\ne a_S$, that is, to the set
\begin{equation}\label{eq:intersection}
N(z,a)=\bigcap_{S\in\cS\,:\,z_S\ne a_S}S.
\end{equation}
Since $z\ne a$, the set $N(z,a)$ is contained in some $S\in\cS$, and therefore at most one of its names rejects $h$. If there is such a name, we call it the \emph{candidate} and denote it by $f_a(h,z)$. It need not be the name assigned to the old test in its slot. If there is no candidate, we write $f_a(h,z)=\bot$.

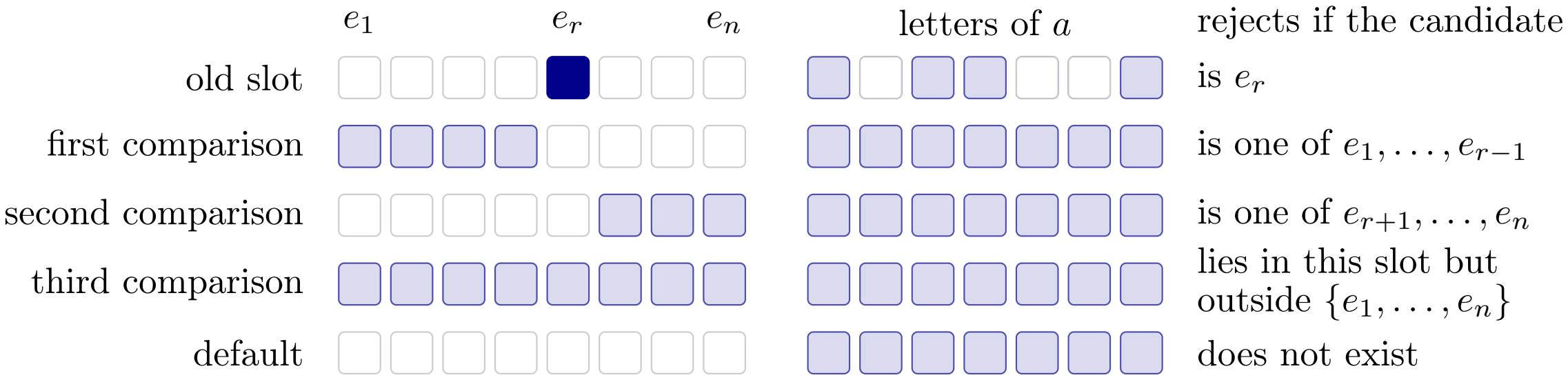
\begin{figure}[t]
\centering
\begin{tikzpicture}[x=0.5cm,y=0.66cm,font=\small,
  box/.style={rounded corners=1.5pt,minimum size=0.4cm,inner sep=0pt},
  shown/.style={box,draw=linkblue!70,fill=linkblue!14},
  hidden/.style={box,draw=black!20}]
  % one row for each test: its height, its label, the condition on the candidate,
  % and the first and the last of the names that it shows
  \foreach \y/\test/\condition/\first/\last in {
      1/{old slot}/{is $e_r$}/5/5,
      2/{first comparison}/{is one of $e_1,\ldots,e_{r-1}$}/1/4,
      3/{second comparison}/{is one of $e_{r+1},\ldots,e_n$}/6/8,
      4/{third comparison}/{\shortstack[l]{lies in this slot but\\outside $\{e_1,\ldots,e_n\}$}}/1/8,
      5/{default}/{does not exist}/1/0} {
    \node[anchor=east] at (0.2,-\y) {\test};
    \foreach \c in {1,...,8} \node[hidden] at (\c,-\y) {};
    \foreach \c in {1,...,8} {\ifnum\c<\first\else\ifnum\c>\last\else \node[shown] at (\c,-\y) {};\fi\fi}
    \foreach \c in {1,...,7} \node[shown] at (\c+9,-\y) {};
    \node[anchor=west] at (16.8,-\y) {\condition};
  }
  \node[box,draw=linkblue,fill=linkblue] at (5,-1) {};
  \foreach \c in {2,5,6} \node[hidden,fill=white] at (\c+9,-1) {};
  \foreach \c/\name in {1/$e_1$,5/$e_r$,8/$e_n$} \node at (\c,-0.2) {\name};
  \node at (13,-0.2) {letters of $a$};
  \node[anchor=west] at (16.8,-0.2) {rejects if the candidate};
\end{tikzpicture}
\caption{The four new tests that come from an old test with name $e_r$, and the default test, which occurs only once in the new list. Every test shows the data that are blue in its row. The letters of $a$ are shown schematically. In the first row, the box for $a_S$ is white precisely when $e_r\in S$. For a concept whose last word differs from $a$, the last column gives the rejection rule for each test.}
\label{fig:round}
\end{figure}

We now add one slot, indexed by $j$, for the default test. For each old slot $t$, we also add three comparison slots, indexed by $j$, $t$, and the kind of display. The tests in the added slots show all of $a$ and reject no concept $(h,z)$ with $z=a$. For $z\ne a$, the rules are as follows.
\begin{itemize}
\item The \emph{default test} shows only $a$ and rejects $(h,z)$ if $f_a(h,z)=\bot$.
\item The three \emph{comparison tests} for an old slot each show $a$ and the corresponding display of the old test in that slot. They reject $(h,z)$ only if its candidate belongs to this slot. In that case, the first test rejects if the candidate occurs in the first display, the second if it occurs in the second display, and the third if it does not occur in the third display.
\end{itemize}
By the default test we always mean the one added in the current round. A test's slot and the data it shows determine which concepts it rejects. As \cref{fig:round} illustrates, a list with $s$ slots becomes a list with $4s+1$ slots, so the number of slots after $k$ rounds depends only on $k$.

In the first round, the old list is empty, so $\cS=\{\varnothing\}$ and $a$ is a single letter. The only test in the list is the default test, which shows this letter and rejects every concept except the target. In the second round, there is one old slot, and $\cS$ consists of $\varnothing$ and of the sets $\{f\}$, where $f$ is a name of a test that can occur in this slot. If the old test has the name $e$, then the new test in the old slot shows all letters of $a$ except $a_{\{e\}}$. Suppose $z$ differs from $a$ only at $\{f\}$. Then $N(z,a)=\{f\}$, so the candidate for $(h,z)$ is $f$ if $f$ rejects $h$, and there is no candidate otherwise. If the words differ at $\varnothing$ or at two or more singletons, then $N(z,a)=\varnothing$, so there is no candidate.

\begin{lemma}\label{lem:once}
Property \eqref{eq:once} holds after every round.
\end{lemma}

\begin{proof}
We proceed by induction on the number of rounds. Consider a new concept $(h,z)$, and suppose first that $z=a$. Only the tests in old slots can reject $(h,z)$, and each does so precisely when its predecessor rejects $h$. By the induction hypothesis, no test rejects $(h,z)$ if $h$ is the old target, and exactly one does otherwise.

Suppose now that $z\ne a$. If $(h,z)$ has no candidate, then the default test rejects it, and no other test does. Otherwise, let $f=f_a(h,z)$, and let $e$ be the name assigned to the old test in the slot of $f$. The default test does not reject $(h,z)$, and neither do the comparison tests for the other old slots. Moreover, the new test in an old slot rejects $(h,z)$ if and only if the name assigned there is $f$. Hence, if $f=e$, then $(h,z)$ is rejected by the test in the slot of $f$, and by none of the three comparison tests for this slot. If $f\ne e$, then $(h,z)$ is rejected by none of the tests in the old slots, and by exactly one of these three comparison tests.
\end{proof}

\subsection{Analysis}\label{sec:analysis}

Let $\cX_{k,q}$ be the set of all tests that can occur in the list after the last round, and let $\cH_{k,q}\subseteq\{0,1\}^{\cX_{k,q}}$ be the class that we have constructed. Both sets are finite. Moreover, distinct concepts remain distinct as functions on $\cX_{k,q}$. Indeed, every concept $h$ can be the target, and by \cref{lem:once}, a list with target $h$ contains, for every other concept $h'$, a test that rejects $h'$ but not $h$.

\paragraph{Guessing the target.}
We first show that it is hard to guess the target from the tests in fewer than $k$ slots of the final list if these slots are fixed in advance.

\begin{lemma}\label{lem:guess}
Let $1\le j\le k$, and fix fewer than $j$ slots of the list after round $j$. Every rule, even a randomized one, that guesses the target from the tests in these slots is correct with probability at most $2^{j-1}/q$.
\end{lemma}

\begin{proof}
We proceed by induction on $j$. Let $(h^\star,a)$ be the target after round $j$. Suppose first that every fixed slot is old. This includes the case $j=1$, in which no slot is fixed. Let $S$ be the set of names assigned to the old tests in the fixed slots. Since $|S|<j\le k$, we have $S\in\cS$, and $S$ is determined before we draw $a$. Each observed test shows a name in $S$ and hence omits the letter $a_S$. Given the old list, the names, and all other letters of $a$, the observed tests are determined, and $a_S$ is still uniform on $[q]$. Therefore, the guess is correct with probability at most $1/q$.

Suppose now that at least one of the fixed slots was added in round $j$, so $j\ge2$. Set one such slot aside. Each test is determined by $a$ and the triple $(u,v,r)$ drawn for at most one old slot. We say that the test \emph{refers} to this old slot. The default test refers to none. Let $R$ be the set of old slots to which the remaining observed tests refer. Then $R$ is fixed in advance and $|R|<j-1$. Given the old tests in $R$, we can simulate the remaining observations by drawing $a$ and one triple per slot in $R$ as in the construction. All tests that refer to the same slot use the same triple. This gives the correct joint distribution. Indeed, conditional on the old list, the word $a$ and the triples are independent, and the law of each triple depends only on the test in its slot.

This simulation also gives us the test we set aside, unless it is a comparison test that refers to an old slot outside $R$. In that case, let $\beta$ be the test in that old slot and $D$ the display shown by the comparison test. We replace $D$ by a display of the same kind drawn independently under $P_{\mathrm{ref}}$. We extend the guessing rule arbitrarily to observations that were previously impossible. Now condition on the old list, $a$, and the draws for the slots in $R$. This fixes the target and every observation except $D$. By \cref{lem:display}, each value of $D$ is at most twice as likely under $P_\beta$ as under $P_{\mathrm{ref}}$. Averaging, we conclude that the original guess is at most twice as likely to be correct as the simulated guess.

In either case, deleting the last word of the simulated guess gives a randomized guess for the old target $h^\star$ based only on the old tests in $R$. This rule succeeds whenever the simulated guess is correct. Since $|R|<j-1$, by the induction hypothesis, it recovers $h^\star$ with probability at most $2^{j-2}/q$. Therefore, the original guess is correct with probability at most $2\cdot2^{j-2}/q=2^{j-1}/q$.
\end{proof}

A compression map chooses the examples that it retains only after it has seen the whole list. However, the number of its possible choices does not depend on $q$, so a union bound at the end of the proof will suffice.

\paragraph{The VC dimension.}
By \eqref{eq:once}, the concepts realize at most $m+1$ patterns of labels on $m$ tests from a single list. To bound the VC dimension, we must allow tests from different lists. We count patterns by working backward through the rounds. The key is to choose a last word $z$ so that we lose only a small fraction of the $2^m$ possible patterns by restricting attention to concepts of the form $(h,z)$. Once $z$ is fixed, only the old concept $h$ varies. A single test, however, may correspond to several old tests. For instance, if $a\ne z$, the default test showing $a$ rejects $(h,z)$ precisely when none of the names in $N(z,a)$ rejects $h$.

For this reason, we work with sets of tests from the start. Think of the class as a binary matrix whose rows are the concepts. After a given round, let $T$ be a set of at most $k$ tests that can occur together in the list. We call the set of all concepts that are rejected by at least one test in $T$ a \emph{column}, and we call its complement a column as well. For example, the empty set and the set of all concepts are columns, since $T$ may be empty. The \emph{pattern} of a concept $h$ on columns $A_1,\ldots,A_m$ is the vector $(\mathbf 1\{h\in A_1\},\ldots,\mathbf 1\{h\in A_m\})$. Let $p_j(m)$ be the largest fraction of the $2^m$ patterns that can be realized by the concepts after round $j$ on $m$ columns. The columns may come from different lists, and they may coincide. Before the first round, there is only one concept, so $p_0(m)=2^{-m}$. We suppress the dependence of $p_j(m)$ on $k$, $q$, and the choices of moduli and identifications in each round. The following bound is uniform over all these choices.

\begin{lemma}\label{lem:patterns}
There is a universal constant $C>0$ such that, for all $m\ge1$ and $1\le j\le k$,
\[
p_j(m)\le p_{j-1}(m)+Ck^3m^6\,2^{-m/12}+2\exp(-m/72).
\]
\end{lemma}

\begin{proof}
Let $A_1,\ldots,A_m$ be columns after round $j$. For each $i\in[m]$, fix a possible list $L_i$ and a set $T_i$ of at most $k$ tests in $L_i$ that defines $A_i$ up to complementation. Let $a^i$ be the last word of the target of $L_i$. Complementing a column flips one bit in every pattern and hence preserves the number of realized patterns. We may thus take $A_i$ to be the set of concepts rejected by at least one test in $T_i$ if $T_i$ omits the default test of $L_i$, and the complement of this set otherwise. By \eqref{eq:once}, every concept rejected by the default test then lies outside $A_i$.

Suppose $z\ne a^i$. If $(h,z)$ has no candidate, it is rejected by the default test and hence lies outside $A_i$. Otherwise, its candidate determines which test in $L_i$ rejects it. In fact, for every name $e$, the rules specify the test $\tau_i(e)$ that would reject a concept with candidate $e$, even if there is no such concept. We set $b_i(e)=1$ if $T_i$ contains exactly one of $\tau_i(e)$ and the default test, and $b_i(e)=0$ otherwise.

\emph{Fixing the last word.} Fix a word $z$. We claim that $\{h:(h,z)\in A_i\}$ is a column after round $j-1$ for every $i\in[m]$. If $z=a^i$, only tests in old slots can reject $(h,z)$, and they do so precisely when their predecessors reject $h$. We thus replace the tests in $T_i$ in old slots by their predecessors, discard the others, and keep the same choice of whether to complement. If $z\ne a^i$, then $(h,z)\in A_i$ if and only if $h$ is rejected by a name $e\in N(z,a^i)$ with $b_i(e)=1$. By \eqref{eq:intersection}, the set $N(z,a^i)$ is contained in some $S\in\cS$, so these are at most $k$ names that can occur together, and the claim follows. Hence, for every fixed word $z$, the concepts $(h,z)$ realize at most a $p_{j-1}(m)$ fraction of all patterns.

Which word should we fix? For every $S\in\cS$, let $w_S$ be a letter that occurs most often among $a^1_S,\ldots,a^m_S$, and let $w=(w_S)_{S\in\cS}$. It remains to bound the fraction of patterns realized by at least one concept $(h,z)$ with $z\ne w$. If a concept has the same candidate with respect to many of the words $a^i$, then this candidate determines a large part of its pattern, and we will see that there are few possibilities for this part. Otherwise, for every $S$, all but a few of the columns $A_i$ that contain $(h,z)$ satisfy $a^i_S=z_S$. For $z\ne w$, this forces the pattern to have unusually few ones, either in total or on one of two fixed sets of positions, and such patterns are rare.

\emph{Many columns with the same candidate.} For a concept $(h,z)$ and a name $e$, let $G_e(h,z)$ be the set of all $i\in[m]$ for which $z\ne a^i$ and $f_{a^i}(h,z)=e$. For each such $i$, the $i$-th bit is $b_i(e)$.

\begin{claim}\label{clm:groups}
Over all concepts $(h,z)$ and all names $e$, there are $O(k^3m^6)$ possibilities for a nonempty set $G_e(h,z)$ together with the bits $b_i(e)$ for $i\in G_e(h,z)$.
\end{claim}

\begin{proof}
We first count the sets $G_e(h,z)\ne\varnothing$. By \eqref{eq:intersection}, a name $e$ that rejects $h$ is the candidate of $(h,z)$ with respect to $a^i$ if and only if $z\ne a^i$ and the words $z$ and $a^i$ agree in all letters indexed by sets $S$ with $e\notin S$. We say that $i$ and $i'$ are $e$-equivalent if the words $a^i$ and $a^{i'}$ agree in all these letters. Thus, $G_e(h,z)$ is obtained from an $e$-equivalence class by removing the indices $i$ with $a^i=z$.

For all but at most $k\binom m2$ names $e$, two indices $i$ and $i'$ are $e$-equivalent only if $a^i=a^{i'}$. Indeed, for every pair with $a^i\ne a^{i'}$, fix a set $S\in\cS$ with $a^i_S\ne a^{i'}_S$. If $i$ and $i'$ are $e$-equivalent, then $e\in S$, and this holds for at most $k$ names $e$. Hence, the names $e$ give at most $1+k\binom m2$ different equivalence relations. Each of them has at most $m$ classes, and there are at most $m+1$ possibilities for the set of all $i$ with $a^i=z$. Altogether, there are $O(km^4)$ possibilities for $G_e(h,z)$.

Next, we count the vectors $(b_1(e),\ldots,b_m(e))$ over all names $e$. Since the choice of which columns to complement is fixed, it suffices to determine for each $i$ whether $\tau_i(e)\in T_i$. This involves at most $km$ tests in all. The default test is never $\tau_i(e)$. A test in an old slot is $\tau_i(e)$ if and only if it shows the name $e$. For a comparison test to be $\tau_i(e)$, the name $e$ must belong to the old slot to which the test refers. In that slot, the first two comparisons check for membership in the corresponding display, and the third checks for absence from the full display. Hence, for each of these tests, the answer depends only on the slot of $e$ and on whether $e$ belongs to a certain (possibly empty) set of consecutive names $e_{i_0},e_{i_0+1},\ldots,e_{i_1}$ for some words $u,v$. We call such a set a \emph{segment}.

If two segments intersect, then they do so in consecutive names. Indeed, suppose that $e_i(u,v)=e_i(u',v')$ for $i=i_0,i_1$, where $i_0<i_1$. Then $v$ and $v'$ agree in the first $i_1$ letters, and $u$ and $u'$ agree from position $i_0$ onward. Thus $e_i(u,v)=e_i(u',v')$ for every $i_0\le i\le i_1$. Now let $e$ move along one of the at most $km$ segments. The slot of $e$ does not change, and $e$ enters and leaves each of the other segments at most once. Therefore, the vector $(b_1(e),\ldots,b_m(e))$ takes at most $2km+1$ values on each segment. Outside all segments, it depends only on the slot of $e$, and it is the same for all slots to which none of the tests refer, so it takes at most $km+1$ values there. Thus there are $O(k^2m^2)$ possible vectors. Together with the $O(km^4)$ choices for $G_e(h,z)$, this proves the claim.
\end{proof}

We discard every concept $(h,z)$ for which some set $G_e(h,z)$ has at least $m/12$ elements. Such a set and its bits determine at least $m/12$ positions of the pattern, so they leave at most $2^{m-m/12}$ possible patterns. By \cref{clm:groups}, the fraction of patterns realized by the discarded concepts is $O(k^3m^6\,2^{-m/12})$.

\emph{Few columns with the same candidate.} Let $(h,z)$ be a concept that we have not discarded. We claim that, for every $S\in\cS$, there are fewer than $m/12$ indices $i$ with $(h,z)\in A_i$ and $a^i_S\ne z_S$. Indeed, for every such $i$, the concept $(h,z)$ has a candidate with respect to $a^i$, since otherwise it would not be in $A_i$. By \eqref{eq:intersection}, this candidate belongs to $S$. Since at most one name in $S$ rejects $h$, the candidate is the same for all such $i$, and they all belong to the same set $G_e(h,z)$.

We say that a letter is \emph{frequent} at $S$ if it is equal to $a^i_S$ for at least $m/4$ indices $i$. Suppose first that, for every $S\in\cS$, at most one letter is frequent at $S$. If $(h,z)$ is in at least $m/3$ of the columns, then for every $S$, we have $a^i_S=z_S$ for at least $m/3-m/12=m/4$ indices $i$. Thus, $z_S$ is frequent at $S$, and so is $w_S$, which occurs at least as often. Therefore, $z_S=w_S$. Since this holds for every $S$, a concept $(h,z)$ with $z\ne w$ is in fewer than $m/3$ of the columns.

Suppose now that two different letters are frequent at some $S$. Fix such an $S$ and two such letters. Each letter gives a set of at least $m/4$ indices $i$ at which it occurs as $a^i_S$. Since $z_S$ differs from at least one of the two letters, the pattern of $(h,z)$ has fewer than $m/12$ ones on at least one of these sets.

Thus, for every remaining concept $(h,z)$ with $z\ne w$, the pattern has at most $|J|/3$ ones on a set $J$ of size at least $m/4$. In the first case $J=[m]$, and in the second it is one of the two fixed sets above. In a uniformly random binary string of length $m$, the bits on any fixed $J$ are independent and fair. By Hoeffding's inequality, the probability that at most $|J|/3$ of them are ones is at most $\exp(-|J|/18)\le\exp(-m/72)$. A union bound over at most two choices of $J$ gives $2\exp(-m/72)$. Adding the bounds for the discarded concepts and for those with $z=w$ proves the lemma.
\end{proof}

\paragraph{Completing the proof.}
By \cref{lem:patterns}, the errors of the individual rounds simply add up, and each of them is exponentially small in $m$. This allows us to take the number of rounds exponential in $d$.

\begin{proof}[Proof of \cref{thm:main}]
Let $d$ be a sufficiently large integer, and let $k=\lceil2^{d/50}\rceil$. We apply \cref{lem:patterns} for $j=1,\ldots,k$ with $m=d$ and obtain
\[
p_k(d)\le2^{-d}+Ck^4d^6\,2^{-d/12}+2k\exp(-d/72)<\frac12,
\]
since $4/50<1/12$ and $(\ln 2)/50<1/72$. This bound holds for every $q$. Since the set of all concepts that are rejected by a single test is a column, the concepts of $\cH_{k,q}$ realize fewer than $2^{d-1}$ labelings on any $d$ points in $\cX_{k,q}$.

Let $Q$ be a nonempty set of integers $q\ge2$. We combine the classes $\cH_{k,q}$ with $q\in Q$ into a single class $\cH_Q$. We regard the domains $\cX_{k,q}$ as disjoint. Their union, together with a set $Y$ of $d$ further points, is the domain of $\cH_Q$. To form $\cH_Q$, we take all concepts in the classes $\cH_{k,q}$ and all functions from $Y$ to $\{0,1\}$, extending each by the value one outside its own domain.

We claim that $\VC(\cH_Q)=d$. The set $Y$ is shattered. Suppose for contradiction that a set of $d+1$ points is shattered as well. Since some concept must label all $d+1$ points zero, they lie in a single part of the domain. As $|Y|=d$, this part must be $\cX_{k,q}$ for some $q\in Q$. On any $d$ of these points, the concepts of $\cH_{k,q}$ realize fewer than $2^{d-1}$ labelings, and all other concepts together add at most one more. Thus even these $d$ points are not shattered, a contradiction.

Let $s$ be the number of slots after $k$ rounds. Consider a proper sample compression scheme for $\cH_Q$ with at most $M$ tags, and suppose that some $q\in Q$ satisfies
\[
q>M(2s+2)^{k-1}.
\]
We claim that the kernel size of the scheme is at least $k$. Consider the random list for this $q$, with all tests labeled zero. The concepts of $\cH_Q$ that do not come from $\cH_{k,q}$ are equal to one on these tests, so by \cref{lem:once}, the target is the only concept in $\cH_Q$ that is consistent with this sample. Hence, the scheme must reconstruct the target. Suppose for contradiction that its kernel size is $\kappa<k$. Fix a tag and a sequence of at most $\kappa$ slots. Since the sequence specifies the order and repetitions, the tests in the distinct slots determine the input to the reconstruction map. An output outside $\cH_{k,q}$ cannot be the target, so we may replace it by a fixed concept in $\cH_{k,q}$. By \cref{lem:guess}, the probability of a correct guess is at most $2^{k-1}/q$. Padding with blanks to length $k-1$ gives at most $M(s+1)^{k-1}$ choices for the tag and sequence. By a union bound, the probability that any of these guesses is correct is at most
\[
M(s+1)^{k-1}\cdot\frac{2^{k-1}}q=\frac{M(2s+2)^{k-1}}q<1.
\]
Thus, for some list, no choice of tag and sequence allows the scheme to reconstruct the target, a contradiction.

For part~(ii), we let $Q$ consist of a single integer $q>M(2s+2)^{k-1}$. Then the domain is finite. For part~(i), we let $Q$ be the set of all integers $q\ge2$. Then the domain and the class are countable, and for every number $M$ of tags, some $q\in Q$ satisfies $q>M(2s+2)^{k-1}$, since $s$ depends only on $k$. In both cases, the kernel size is at least $k\ge2^{d/50}$. In every sample used to prove these bounds, all labels are zero and the target is the unique consistent concept.
\end{proof}

\section*{Acknowledgments}

Steve Hanneke acknowledges support by grant no.\ 2024243 from the United States--Israel Binational Science Foundation (BSF).

\section*{AI Disclosure}

The proof was obtained and simplified using ChatGPT 6.3 Astra. The manuscript was subsequently written by the authors with additional assistance from Claude, ChatGPT, and Gemini. The authors take full responsibility for all content in the paper.

\clearpage
\phantomsection\addcontentsline{toc}{section}{References}
\renewcommand{\bibfont}{\small}
\urlstyle{same}
\bibliography{references}

\end{document}